\documentclass[lettersize,journal]{IEEEtran}
\usepackage{booktabs}
\usepackage{amssymb}
\usepackage{makecell}
\usepackage{tabularx}
\usepackage{hhline}
\usepackage{multirow}
\usepackage{amsmath,amsfonts}
\usepackage{xcolor}
\usepackage{caption}
\usepackage{float} % Make sure this package is loaded
\usepackage{array}
\usepackage[caption=false,font=normalsize,labelfont=sf,textfont=sf]{subfig}
\usepackage{textcomp}
\usepackage{stfloats}
\usepackage{url}
\usepackage{verbatim}
\usepackage{graphicx}
\usepackage{cite}
\usepackage{color}
\usepackage{xcolor}

\usepackage[colorlinks=true, allcolors=blue]{hyperref}
\usepackage{cleveref}
\usepackage{algorithm}
\usepackage{algpseudocode}

\newcommand{\nounderlineurl}[1]{{%
  \hypersetup{hidelinks}%
  \href{#1}{\nolinkurl{#1}}%
}}

\begin{document}
% \title{Multimodal Prior-Guided Hallucination Suppression for \\ Remote Sensing Image Change Captioning}
\title{Towards Trustworthy Change Captioning: A Semantic-Guided Framework for  Hallucination Suppression in Remote Sensing Images}%用语义逻辑去约束视觉特征的物理计算过程

\author{Zhongxiang Xie, Shuangxi Miao, Pinzhou Guan, Yelu Zeng, Wei Su,
Jianxi Huang, \\Pedram Ghamisi, J\'on Atli Benediktsson, and Jing Yao
\thanks{This work was supported by the National Key R\&D Program of China under Grant 2023YFB3907600.}
\thanks{Z. Xie, S. Miao, P. Guan, Y. Zeng, and W. Su are with the College of Land Science and Technology, China Agricultural University, Beijing 100193, China (zx\_xie@cau.edu.cn; miaosx@cau.edu.cn; guanpinzhou2002@cau.edu.cn; zengyelu@cau.edu.cn; suwei@cau.edu.cn).}
\thanks{J. Huang is with the Faculty of Geosciences and Engineering, Southwest Jiaotong University, Chengdu 610031, China (jxhuang@swjtu.edu.cn).}
\thanks{P. Ghamisi and J. A. Benediktsson are with the Faculty of Electrical and Computer Engineering, University of Iceland, Reykjavik 101, Iceland (p.ghamisi@gmail.com; benedikt@hi.is).}
\thanks{J. Yao is with the Aerospace Information Research Institute, Chinese Academy of Sciences, Beijing 100094, China (jasonyao92@gmail.com).}
}
\maketitle

\begin{abstract}
Remote sensing image change captioning (RSICC) aims to describe bi-temporal changes with natural language, but its reliability is often compromised by object hallucination and insufficient direction-aware modeling. Existing methods may generate visually plausible but non-existent entities due to ambiguous overhead imagery, while symmetric change operators provide limited cues for distinguishing appeared from disappeared objects. To address these issues, we propose TrustCC, a reliability-oriented framework that enhances semantic grounding and asymmetric change perception for trustworthy change captioning. Specifically, TrustCC mines scene-level semantic priors from bi-temporal images via a vision-language foundation model (VLM) and grounds them into visual features to alleviate semantic ambiguity. It further introduces a semantic-guided asymmetric change perception operator that decomposes temporal differences into ``addition'' and ``removal'' streams for more explicit transition modeling. A visual-semantic fusion decoder then adaptively integrates cross-modal contexts for caption generation. Crucially, we adapt Caption Hallucination Assessment with Image Relevance (CHAIR) to the RSICC evaluation protocol for reference-based object hallucination assessment, complementing conventional captioning metrics. Extensive experiments on LEVIR-CC and WHU-CDC demonstrate that TrustCC achieves competitive scores of 79.79 and 88.91 on the unified captioning metric $S_m^*$, while reducing instance-level $\text{CHAIR}_i$ to 8.72\% and 10.87\%, respectively. Code and weights will be available at \nounderlineurl{https://github.com/zxXie-Air/TrustCC} after a possible publication.
\end{abstract}

\section{Introduction}
\IEEEPARstart{R}{emote} sensing (RS) image change captioning (RSICC) seeks to describe Earth’s dynamics from bi-temporal images using natural language~\cite{Mask}. Unlike conventional change detection (CD), which mainly identifies where changes occur, RSICC further explains what has changed and how the scene has evolved, providing intuitive and human-interpretable information for urban planning, disaster assessment, and environmental monitoring~\cite{secondcc,sun2024lightweight}. Driven by advances in deep visual representation learning and vision-language modeling, RSICC has attracted increasing attention as a bridge between change understanding and description generation~\cite{2026scnet}. Nevertheless, generating reliable change descriptions remains challenging due to the semantic ambiguity of overhead imagery and the difficulty of accurately modeling complex bi-temporal transitions.

\begin{figure}[t!]
    \centering
    \includegraphics[width=1.0\columnwidth]{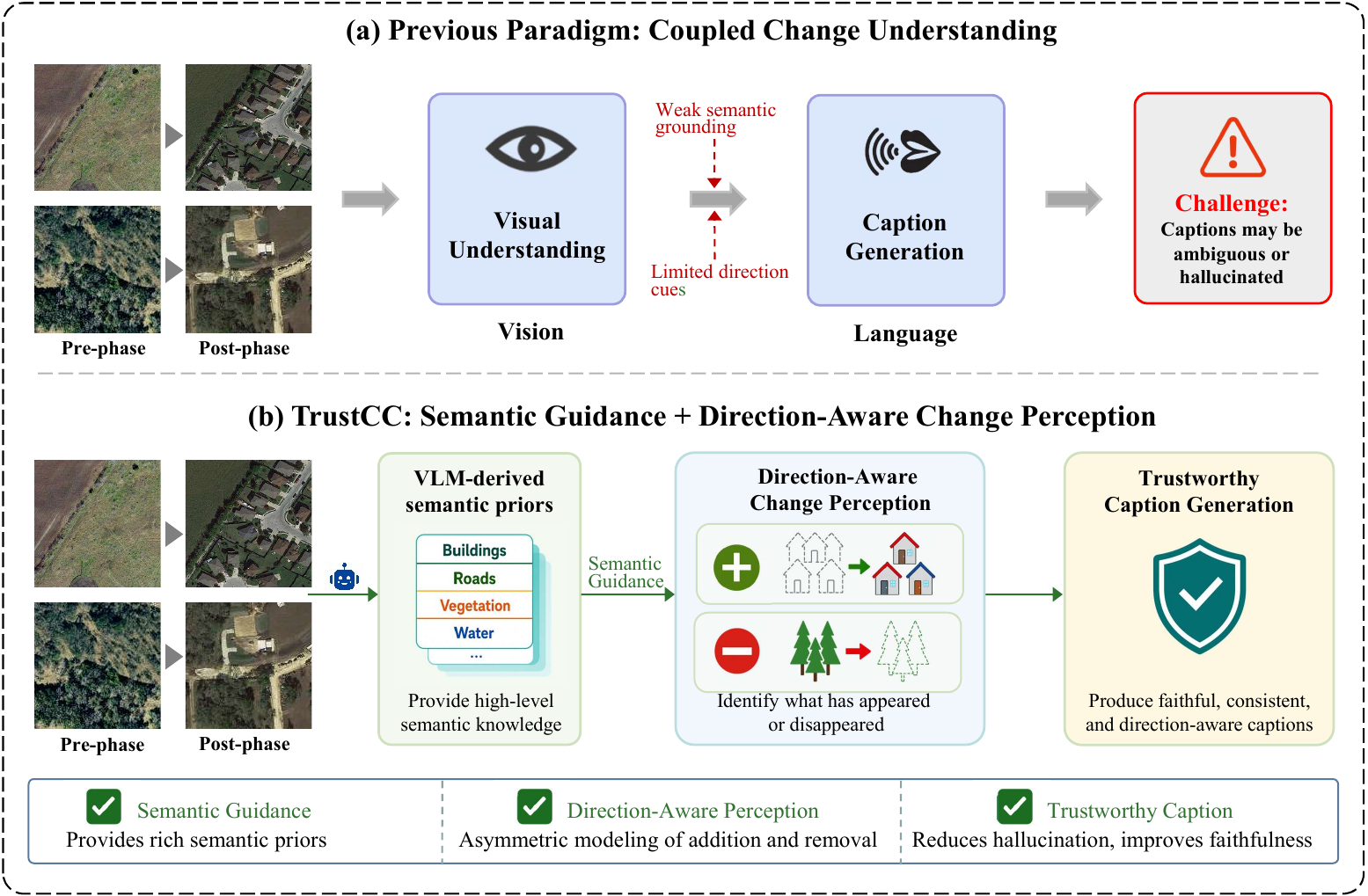}
    \caption{Illustration of the conventional coupled paradigm and the proposed TrustCC framework for RSICC.}
    \label{state}
\end{figure}

One critical concern in RSICC is object hallucination, where a generated caption mentions objects that are not actually supported by the input images~\cite{rohrbach2018object}. Due to the overhead viewpoint, dense small targets, and substantial inter-class visual similarity of RS imagery, models primarily relying on visual difference-based representations may produce semantically plausible yet visually ungrounded descriptions~\cite{shen2020remote,2022change}. Although recent methods incorporate semantic knowledge or auxiliary CD supervision to improve change understanding~\cite{semanticc,mutlitask,tmm}, they usually involve additional pixel-level supervision, pseudo-label generation, or multi-stage joint training~\cite{zou2025remote}. However, the factual consistency of generated captions remains insufficiently examined. Compounding this issue, existing RSICC evaluation protocols predominantly rely on reference-based metrics from natural language processing and image captioning, such as BLEU-N and CIDEr-D~\cite{bleu,cider}. These metrics effectively measure linguistic overlap and semantic similarity, but fail to explicitly penalize fabricated visual entities~\cite{rohrbach2018object,liu2026seeing,anderson2025measuring}. Consequently, a model may achieve competitive captioning scores by matching common expressions in the reference corpus while still producing object-level hallucinations. This limitation highlights the need for explicit semantic grounding during caption generation, as well as an evaluation protocol that explicitly assesses object-level hallucination.

Another important limitation stems from how bi-temporal changes are represented. RSICC is closely related to remote sensing CD, and many existing methods inherit CD-style interaction strategies, such as feature concatenation, absolute differencing, similarity measurement, and attention-based fusion~\cite{rsiccformer,chg2cap,iccv21,xie2026fsg}. These designs are effective for identifying whether and where changes occur, and recent RSICC methods further enhance them with key-change perception, auxiliary CD supervision, or large language model (LLM)-based decoders~\cite{wang2024changeminds,kcfi}. However, change captioning requires more than change localization. Compared with change detection, it places stronger demands on directional semantic modeling. For instance, the construction and demolition of a building may produce similar spatial patterns of change, yet they correspond to fundamentally different semantic transitions and require distinct linguistic descriptions. In this sense, many conventional change operators are insufficiently expressive: concatenation leaves the temporal relation to be implicitly learned by the decoder, while symmetric operators such as $|F_2-F_1|$ and cosine distance mainly capture the magnitude of feature discrepancy but provide limited discriminative evidence for ``addition'' and ``removal''~\cite{li2026changevlm,SCD2020}. As a result, the decoder has to infer directional semantics largely from data-driven supervision, which may be unreliable when annotations are scarce or scenes contain multiple fine-grained changes~\cite{rsiccformer}. This motivates a more direction-aware change representation that structures bi-temporal differences into appearance and disappearance cues for caption generation.

Recently, vision-language foundation models (VLMs) have exhibited remarkable generalization across diverse downstream tasks, such as zero-shot classification and CD~\cite{el2025enhancing,dong2024changeclip}. By leveraging large-scale pretraining on multimodal data, VLMs capture rich visual-semantic correlations and provide transferable domain knowledge without requiring extensive dense annotations. Despite their success, using VLMs as explicit zero-shot semantic providers to alleviate hallucination in RSICC remains insufficiently explored. Incorporating VLM-derived priors can provide high-level semantic cues and facilitate more reliable, context-aware change descriptions, bridging the gap between visual inputs and natural language outputs~\cite{semanticc}.

Motivated by these observations, we propose TrustCC, a reliability-oriented RSICC framework that improves change captioning through semantic grounding and direction-aware change perception. Concretely, we first introduce a RemoteCLIP-based zero-shot semantic prior mining strategy~\cite{liu2024remoteclip}, which extracts scene-level priors from each temporal image without dense semantic annotations. These priors are further grounded into visual features through cross-modal interaction, providing explicit cues to reduce overhead-view ambiguity. Building on the semantically enriched representations, we design a Semantic-Guided Asymmetric Change Perception (SACP) module to organize bi-temporal differences into ``addition'' and ``removal'' streams. Instead of relying solely on symmetric operators that mainly measure feature discrepancy, SACP explicitly models directional transition cues and enhances caption-relevant representations. Finally, a visual-semantic fusion decoder integrates cross-modal contexts to regulate semantic priors during caption generation. Fig.~\ref{state} illustrates the conventional coupled paradigm and our proposed TrustCC framework. To further assess factual reliability, we introduce CHAIR into the RSICC evaluation protocol, providing a reference-based assessment of object hallucination to complement conventional captioning metrics. To summarize, the main contributions of this work are as follows:

\begin{enumerate}
\item We propose TrustCC, a reliability-oriented RSICC framework that integrates semantic prior grounding and direction-aware change perception to jointly improve descriptive richness and factual reliability.
\item Leveraging the strength of RS VLMs, we devise a semantic prior mining and grounding strategy that provides explicit scene-level cues without requiring dense annotations, thus alleviating semantic ambiguity in complex overhead imagery.

\item A Semantic-Guided Asymmetric Change Perception module is designed to decompose bi-temporal differences into ``addition'' and ``removal'' streams. This decoupled formulation provides targeted directional cues for more accurate and semantically rich change descriptions.

\item Beyond architectural design, we introduce CHAIR into the RSICC evaluation protocol to quantify object hallucination based on reference descriptions, complementing conventional captioning metrics with an object-level assessment.

\end{enumerate}

The remainder of this article is organized as follows. Section~\ref{s2} reviews related work on RS image change captioning, foundation models, and hallucination evaluation. Section~\ref{s3} elaborates on the proposed TrustCC framework and its core modules. Section~\ref{s4} describes the experimental setup and presents comparisons with state-of-the-art methods, ablation studies, and hallucination analysis. Finally, Section~\ref{s5} concludes the paper and discusses future work.

\begin{figure*}[t]
    \centering
    \includegraphics[width=\textwidth]{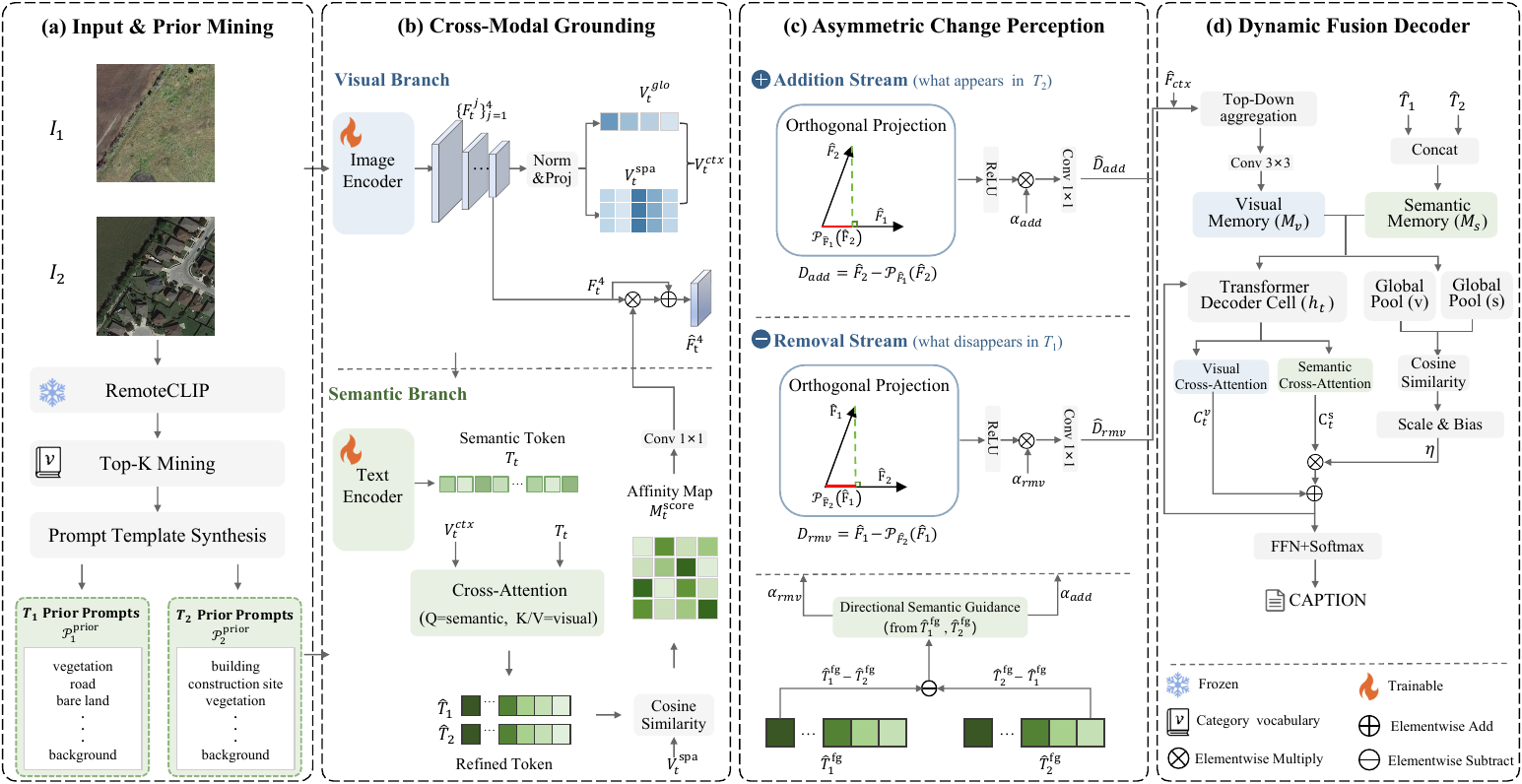}
    \caption{Overview of the proposed TrustCC framework. The framework consists of four parts: (a) semantic prior mining from bi-temporal images using a vision-language model, (b) cross-modal semantic grounding for aligning semantic priors with visual features, (c) semantic-guided asymmetric change perception for modeling addition and removal cues, and (d) dynamic visual-semantic fusion decoding for generating reliable change captions.}
    \label{FRAME}
\end{figure*}

\section{Related Work}\label{s2}
\subsection{Remote Sensing Image Change Captioning}
Representative RSICC studies generally follow an encoder--decoder framework, in which a visual encoder extracts bi-temporal features and a language decoder transforms change representations into natural sentences~\cite{chouaf2021captioning,liu2023progressive,huang2020image,shding}. Subsequent works have shifted from simple feature fusion to more effective temporal interaction and change-aware representation learning~\cite{jag,tu2023adaptive,chg2cap,liu2024rscama}. Qiu et al. introduced transformer-based bi-temporal feature interaction to capture changed regions and generate corresponding descriptions, while RSICCFormer further enhanced cross-temporal modeling through multi-stage feature fusion and attention mechanisms~\cite{iccv21,rsiccformer}. Chang and Ghamisi proposed Chg2Cap, which explored a hierarchical self-attention design to learn change-related semantic embeddings without explicit mask supervision, improving the alignment between changed regions and generated captions~\cite{chg2cap}. These studies have substantially advanced RSICC by improving temporal feature interaction, change localization, and caption decoding.

Recent studies have incorporated more structured change information, semantic cues, or auxiliary supervision into RSICC. CD4C utilizes binary change masks to guide the captioning process and help the model focus on changed regions~\cite{li2025cd4c}. MCINet formulates change interpretation as a multitask problem and jointly performs change detection and change captioning, thereby improving spatial localization and semantic understanding~\cite{mcinet}. Prompt-based methods, such as Prompt-CC, introduce learnable prompts to guide caption generation and improve the adaptability of visual-language representations~\cite{prompt-cc}. More recently, foundation-model-assisted methods have been explored to enhance semantic understanding and caption generation in RSICC~\cite{semanticc,wang2024changeminds,kcfi}. These works indicate that RSICC is gradually moving from purely visual feature fusion toward more structured, semantic-aware, and knowledge-enhanced change captioning.

Despite these advances, the factual reliability of RSICC remains insufficiently explored. Existing methods rely on visual difference features, auxiliary supervision, or implicitly learned temporal interactions, which may be insufficient for resolving semantic ambiguity in overhead imagery and can lead to visually unsupported object descriptions. In addition, conventional change representations are effective for locating changed regions but provide limited explicit evidence for modeling directional semantic transitions, such as object appearance and disappearance. This limitation may weaken the factual precision of generated captions in complex scenes. Furthermore, current RSICC studies mainly rely on reference-based metrics from natural language processing and image captioning, which measure linguistic similarity but do not directly assess object-level hallucination. Therefore, RSICC requires not only semantic grounding and direction-aware change perception but also hallucination-aware evaluation.

\subsection{Foundation Models and Semantic Guidance in Remote Sensing}
Foundation models, including vision-language models (VLMs) and large language models (LLMs), have recently provided new opportunities for RS interpretation~\cite{lu2025vision}. VLMs such as CLIP and RemoteCLIP offer transferable visual-semantic knowledge for zero-shot recognition and semantic grounding, which is valuable for RSICC because limited dense supervision and ambiguous overhead views make reliable object-level semantics difficult to infer from visual features alone~\cite{radford2021learning,liu2024remoteclip}. Recent studies have exploited semantic guidance or foundation-model knowledge for RS tasks~\cite{li2023rs,jiang2025adaptvfms,lin2024clip}. For example, ChangeCLIP adapts CLIP-style representations to CD by transferring vision-language knowledge into bi-temporal feature modeling~\cite{dong2024changeclip}. Semantic-CC further incorporates foundational knowledge and semantic guidance into RSICC, manifesting that external semantics can improve description generation~\cite{semanticc}. LLM-based methods such as ChangeMinds and KCFI inject key change features or structured change cues into large language decoders, improving the fluency and descriptiveness of generated captions~\cite{wang2024changeminds,kcfi}. Despite their effectiveness, many existing foundation-model-assisted or semantic-guided change interpretation methods still rely on auxiliary supervision, task-specific adaptation, or complex multi-stage training. In contrast, our work explores RemoteCLIP-derived zero-shot priors as explicit scene-level cues for reliability-oriented RSICC, aiming to alleviate semantic ambiguity without dense annotations. Moreover, the semantic knowledge encoded in foundation models is not always explicitly exploited to constrain object descriptions during caption generation.

\subsection{Hallucination Evaluation in Vision-Language Tasks}

Image captioning and RSICC are commonly evaluated with reference-based metrics, including BLEU-N, METEOR, ROUGE-L, and CIDEr-D, which measure n-gram overlap, lexical matching, or consensus with human references~\cite{bleu,meteor,rouge,cider}. Although these metrics are effective for assessing linguistic similarity, they do not explicitly verify whether the objects mentioned in a generated caption are visually supported by the input image. This limitation has motivated increasing attention to object hallucination in image captioning, where models generate plausible but non-existent entities. Rohrbach et al. introduced CHAIR to quantify hallucinated object mentions, providing a direct measure of object-level factual consistency beyond conventional captioning scores~\cite{rohrbach2018object}.

Recently, hallucination has also attracted attention in RS multimodal tasks. For example, RSHallu provides a remote-sensing-oriented taxonomy and benchmark for evaluating hallucinations in RS multimodal large language models~\cite{zhou2026rshallu}, while RSHBench analyzes factual and logical hallucinations caused by visual grounding failures in RS visual question answering~\cite{liu2026seeing}. Other studies have also investigated hallucination measurement and mitigation in RS vision-language dataset generation~\cite{anderson2025measuring}. These works indicate that factual reliability is becoming an important concern in RS vision-language research. However, hallucination-aware evaluation remains underexplored in RSICC, where overhead viewpoints, small objects, and bi-temporal semantic transitions make visual grounding particularly challenging. Therefore, we introduce CHAIR into the RSICC evaluation protocol to complement conventional captioning metrics and provide a reference-based assessment of object hallucination.

\section{Methodology}\label{s3}
\subsection{Method Overview}
The overall architecture of TrustCC, illustrated in Fig.~\ref{FRAME}, is designed to systematically enhance semantic grounding and direction-aware change perception for trustworthy change captioning. Initially, the zero-shot multimodal prior mining module extracts scene-level semantic priors from bi-temporal images using RemoteCLIP, alleviating semantic ambiguity caused by complex overhead views. Complementing this, the cross-modal semantic grounding encoder aligns these priors with visual features to obtain semantically informed representations. Furthermore, the semantic-guided asymmetric change perception module explicitly decomposes temporal differences into ``addition'' and ``removal'' streams, enabling the model to capture directional semantic transitions beyond symmetric change responses. Finally, the dynamic visual-semantic fusion decoder adaptively integrates visual and semantic contexts to support reliable caption generation.

\begin{table*}[t]
\centering
\caption{Overview of the semantic prior construction strategy. The upper part details the semantic vocabulary $\mathcal{V}$ ($M=40$) grouped by macro LULC scenes. The lower part presents the stochastic foreground templates and the fixed background prompt used for zero-shot semantic prior mining via RemoteCLIP.}
\label{tab:semantic_priors}
\resizebox{0.9\textwidth}{!}{
\begin{tabular}{@{}l p{10.5cm}@{}}
\toprule
\multicolumn{2}{c}{\textbf{Part I: Semantic Category Vocabulary $\mathcal{V}$ (Based on AID Taxonomy)}} \\ \midrule
\textbf{Super-category} & \textbf{Specific Categories in Vocabulary} \\ \midrule
\textbf{Urban \& Residential} & Building, Center, Church, Commercial area, Dense residential, Medium residential, Sparse residential, Resort, School \\ \addlinespace
\textbf{Transportation \& Infra.} & Airport, Bridge, Cars, Impermeable surface, Parking lot, Pavement, Port, Railway station, Road, Viaduct \\ \addlinespace
\textbf{Industrial \& Construction} & Construction site, Industrial area, Storage tanks, Warehouse \\ \addlinespace
\textbf{Public \& Recreational} & Baseball field, Park, Playground, Square, Stadium \\ \addlinespace
\textbf{Nature \& Agriculture} & Bare land, Beach, Desert, Farmland, Forest, Lake, Meadow, Mountain, Pond, River, Tree, Vegetation \\ \midrule\midrule

\multicolumn{2}{c}{\textbf{Part II: Prompt Construction Templates for Prior Mining}} \\ \midrule
\textbf{Component} & \textbf{Textual Design} \\ \midrule
\textbf{Foreground Templates} & 1. ``\textit{a remote sensing image of \{\}.}'' \\
\textit{(Stochastically selected}  & 2. ``\textit{a satellite image showing \{\}.}'' \\
\textit{during training)}          & 3. ``\textit{an aerial image containing \{\}.}'' \\
                                   & 4. ``\textit{top-down view of \{\}.}'' \\
                                   & 5. ``\textit{objects in the remote sensing image include \{\}.}'' \\ \addlinespace
\textbf{Background Prompt}    & ``\textit{background terrain and environment of a remote sensing image}'' \\ \addlinespace
\textbf{Final Prior Synthesis}& \textit{[Selected Foreground Template filled with Top-$K$ Categories]} + \textit{[Background Prompt]} \\ \bottomrule
\end{tabular}
}
\end{table*}

%/Offline Semantic Prior Generation
\subsection{Zero-Shot Semantic Prior Grounding (ZSPG)}
\subsubsection{Zero-Shot Multimodal Prior Mining}\label{subsec:prior_mining}
The scarcity of dense semantic annotations leaves change captioning methods vulnerable to hallucinating objects, particularly when relying solely on ambiguous visual cues in complex scenarios. 
To mitigate this, we harness the domain-specific zero-shot recognition capability of RemoteCLIP to mine scene-level semantic priors from bi-temporal images. RemoteCLIP is pre-trained on extensive RS corpora, enabling stronger overhead-view semantic understanding in downstream tasks~\cite{liu2024remoteclip}. Formally, we construct a semantic category vocabulary $\mathcal{V}=\{c_1, c_2, \dots, c_{M}\}$ (where $M=40$), derived from the taxonomy of the benchmark AID dataset~\cite{aid}. 
For each temporal image $I_t$ ($t \in \{1, 2\}$), the probability distribution over $\mathcal{V}$ is computed via RemoteCLIP-based zero-shot inference, and the top-$K$ categories with the highest confidence scores are retrieved to constitute the prior label set $\mathcal{P}_t^\text{c}$. 
These labels are dynamically integrated into one of five stochastic templates (e.g., ``\textit{a remote sensing image of \{\}}'') to synthesize a foreground description, which is subsequently paired with a fixed background prompt to yield the final semantic prior $\mathcal{P}_t^\text{prior}$. Additionally, a random tag dropout strategy (30\% dropout rate) is employed during training to prevent over-reliance on priors. Table~\ref{tab:semantic_priors} details the semantic prior construction process.

\subsubsection{Cross-Modal Semantic Grounding Encoder} Given $I_t$ and $\mathcal{P}_t^\text{prior}$, a dual-branch encoder  is employed to extract and align multi-modal features. More specifically, the visual backbone (RemoteCLIP ViT) extracts a hierarchical feature pyramid $\mathcal{F}_t = \{F_t^j\}_{j=1}^4$, where $F_t^j \in \mathbb{R}^{B \times C \times H \times W}$, spanning from shallow textures to abstract concepts, and projects the deepest representations into a joint space as a global scene vector $V_t^{\text{glo}}\in \mathbb{R}^{B \times C}$ and dense spatial embeddings $V_t^{\text{spa}}\in \mathbb{R}^{B \times C \times H \times W}$. Simultaneously, the text encoder processes the prompts to yield task-adaptive semantic embeddings $T_t \in \mathbb{R}^{B \times N \times C}$, where $N=2$ denotes the background and foreground prompts. This process is summarized as:
\begin{equation}
    \begin{aligned}
        \{\mathcal{F}_t, V_t^{\text{glo}},V_t^{\text{spa}}\} &= \Phi_{\text{img}}(I_t), \quad 
        T_t = \Phi_{\text{txt}}(\mathcal{P}_t^{\text{prior}}).
    \end{aligned}
\end{equation} 

To facilitate context-aware semantic rectification, we refine $T_t$ by grounding it in the visual context. Specifically, the unified visual context $V_t^{\text{ctx}} \in \mathbb{R}^{B\times(1 + HW) \times C}$ is formed by concatenating $V_t^{\text{glo}}$ and flattened $V_t^{\text{spa}}$ along the sequence dimension. Subsequently, we establish a cross-attention mechanism (CrossAttn) where semantic embeddings $T_t$ query the visual context $V_t^{\text{ctx}}$. This step enables $\hat{T}_t$ to incorporate global image context, shifting generic category labels toward image-specific semantic descriptors.
\begin{equation}
    \hat{T}_t = T_t + \gamma \odot \text{CrossAttn}(Q = T_t, K = V_t^{\text{ctx}}, V = V_t^{\text{ctx}}).
\end{equation}
Here, $\odot$ denotes broadcast element-wise multiplication and $\gamma \in \mathbb{R}^{C}$ is a learnable channel-wise scaling vector initialized with a small value for stable cross-modal interaction during early training.

Subsequently,  we compute a dense semantic affinity map $M_t^{\text{score}} \in \mathbb{R}^{B \times N \times H \times W}$ to explicitly guide the visual encoder. The affinity for the $n$-th semantic embedding at spatial location $(h, w)$ is derived via an $L_2$-normalized inner product between the refined semantics $\hat{T}_t$ and the high-level visual embedding $V_t^{\text{spa}}$. To avoid channel imbalance caused by naive concatenation, $M_t^{\text{score}}$ serves as a spatial attention mask to modulate the most abstract feature pyramid layer $F_t^j \in \mathcal{F}_t$ ($j=4$). A residual connection preserves the original visual context, yielding the prior-fused representation $\hat{F}_t^j$:
\begin{equation}
\begin{aligned}
M_t^{\text{score}}(n, h, w) 
&= \left\langle 
\frac{\hat{T}_t(n)}{\|\hat{T}_t(n)\|_2}, 
\frac{V_t^\text{spa}(h, w)}{\|V_t^\text{spa}(h, w)\|_2} 
\right\rangle, \\
\hat{F}_t^j 
&= F_t^j + F_t^j \odot \sigma\left(\text{Conv}_{1\times1}(M_t^{\text{score}})\right), 
\quad j=4,
\end{aligned}
\end{equation}
where $\langle \cdot, \cdot \rangle$ denotes the channel-wise inner product, $\text{Conv}_{1\times1}$ reduces the channel dimension from $N$ to $1$, and $\sigma$ is the Sigmoid activation. The updated visual feature pyramid is assembled as $\hat{\mathcal{F}}_t = \{F_t^1, F_t^2, F_t^3, \hat{F}_t^4\}$. For clarity, $\hat{F}_t$ hereafter denotes features from any scale of $\hat{\mathcal{F}}_t$. 

Through this visual-semantic interaction, the model anchors subsequent change modeling on visually robust and semantically informed representations.

\subsection{Semantic-Guided Asymmetric Change Perception (SACP)}
Standard change feature operators, such as absolute difference and cosine similarity, are inherently symmetric, in that they yield identical feature response magnitudes for both ``appearance'' and ``disappearance''.  While effective in detecting where changes occur, this absence of directionality forces the subsequent caption decoder to rely on abstract visual context rather than factual evidence to infer the change type.
%, often leading to logical hallucinations (e.g., describing a demolition as a construction)
In contrast, we propose the Semantic-Guided Asymmetric Change Perception design. It explicitly disentangles the complex change process into two asymmetric streams—``Addition'' and ``Removal''— and employs a semantic guidance mechanism to filter out non-semantic noise, encouraging the model to perceive change directionality in a more explicit and structured manner.

More specifically, we first compute two complementary directional semantic guidance signals, $G_{\text{add}} \in \mathbb{R}^{B \times C}$ and $G_{\text{rmv}}\in \mathbb{R}^{B \times C}$, from the foreground prompt embedding of  $\hat{T}_t$, denoted as $\hat{T}_t^{\text{fg}} \in \mathbb{R}^{B \times C}$.  By leveraging the unilateral rectification property of ReLU activation, these signals enforce the semantic asymmetry required to distinguish between emerged and vanished objects:
\begin{equation}
G_{\text{add}} = \text{ReLU}(\hat{T}_2^\text{fg} - \hat{T}_1^\text{fg}), \quad
G_{\text{rmv}} = \text{ReLU}(\hat{T}_1^\text{fg} - \hat{T}_2^\text{fg}).
\end{equation}
Here $G_{\text{add}}$ captures semantic concepts more likely associated with objects present in $I_2$ but absent in $I_1$, while $G_{\text{rmv}}$ isolates the reverse. These signals serve as high-level, directional priors for the subsequent visual modulation.

Subsequently, the bi-temporal visual features from the encoder, $\hat{F}_1$ and $\hat{F}_2$, are employed to generate directional difference features, $D_{\text{add}}\in \mathbb{R}^{B \times C \times H \times W}$ and $D_{\text{rmv}}\in \mathbb{R}^{B \times C \times H \times W}$. Since visual features reside in a continuous space, direct subtraction is highly susceptible to environmental noise. Therefore, we employ orthogonal decomposition to geometrically filter out background redundancies. Practically, to ensure numerical stability during geometric manipulation, the features are strictly $L_2$-normalized along the channel dimension prior to the projection. Taking the ``Addition'' stream as an example, we model the addition evidence as the component of the post-temporal features that lies in the orthogonal complement of the pre-temporal feature space. In the ideal case, this can be obtained by removing from $\hat{F}_2$ the component projected onto $\hat{F}_1$. Crucially, to ensure optimization stability and prevent feature degeneration during the early training stages, we implement this process through a residual-like correction strategy. Formally, the added feature $D_{\text{add}}$ is defined by rectifying the standard post-minus-pre subtraction with a projection-based redundancy correction term:
\begin{equation}
    D_{\text{add}} = \text{ReLU} \left( (\hat{F}_2-\hat{F}_1) - \lambda \cdot (\mathcal{P}_{\hat{F}_1}(\hat{F}_2)-\hat{F}_1) \right), 
\end{equation}
where $\mathcal{P}_{\hat{F}_1}(\hat{F}_2) = \frac{\langle \hat{F}_2, \hat{F}_1 \rangle}{\| \hat{F}_1 \|^2 + \epsilon} \cdot \hat{F}_1$ denotes the standard geometric projection of $\hat{F}_2$ onto $\hat{F}_1$. Here, the inner product and the $L_2$ norm are computed pixel-wise along the channel dimension. A small scalar $\epsilon$ is added for numerical stability, and $\lambda \in[0,1]$ is a learnable scalar designed to adaptively control the degree of disentanglement.

To further focus on the changed regions, the semantic signal $G_{\text{add}}$, encapsulating the high-level intent of ``what should have changed'', serves as a global conditioner to dynamically modulate the visual features. Acknowledging that the semantic vector and the visual feature map reside in misaligned manifolds, we first align them via a linear projector $W_p$. Next, an SE-like bottleneck MLP~\cite{hu2018squeeze} is employed to generate a semantic weight $\alpha_{\text{add}}\in \mathbb{R}^{B \times C}$, which is finally applied to the visual difference feature to yield the rectified representation $\hat{D}_{\text{add}}$:
\begin{align}
\alpha_{\text{add}} &= \sigma \left( W_2 \cdot \text{ReLU}(W_1 \cdot W_p G_{\text{add}}) \right), \\
\hat{D}_{\text{add}} &= \text{Conv}_{1\times1} \left( D_{\text{add}} \odot \alpha_{\text{add}} \right),
\end{align}
where $\sigma$ denotes the Sigmoid function, $W_1$ and $W_2$ form a bottleneck MLP structure to capture channel-wise dependencies, $\text{Conv}_{1\times1}$ represents a $1\times1$ convolution for feature refinement, and $\odot$ denotes the channel-wise multiplication.

Analogously, the ``Removal'' stream representation $\hat{D}_{\text{rmv}}$ is derived symmetrically by projecting $\hat{F}_1$ onto $\hat{F}_2$ and guiding with $G_{\text{rmv}}$. Ultimately, this explicit decoupling endows the framework with intrinsic directional awareness, thereby alleviating the ambiguity of symmetric operators and providing more reliable directional cues for caption generation.

\subsection{Dynamic Visual-Semantic Fusion Decoder (DVFD)}
Incorporating semantic guidance and asymmetric perception provides complementary evidence for generating more accurate and semantically informative descriptions. Nevertheless, semantic priors obtained from VLMs may still be imperfect, despite being pre-trained on large-scale RS corpora. Therefore, directly injecting semantic information into the decoder may introduce biased guidance. Accordingly, we design a Dynamic Visual-Semantic Fusion Decoder (DVFD), which adaptively integrates visual and semantic memories during caption generation. Instead of employing computationally expensive LLM-based decoders, which may also introduce hallucination risks~\cite{huang2025survey}, DVFD maintains a well-established Transformer-style architecture~\cite{vaswani2017attention} and leverages visual-semantic consistency to regulate the contribution of semantic cues.

Initially, we consolidate the disentangled feature streams into unified memory banks. The feature set at the $j$-th scale is denoted as $\mathcal{H}_j = \text{Concat}[\hat{F}_{\text{ctx}}^j, \hat{D}_{\text{add}}^j, \hat{D}_{\text{rmv}}^j]$, where $\hat{F}_{\text{ctx}}^j = \text{Concat}[\hat{F}_1^j, \hat{F}_2^j]$ preserves the original visual context. These multi-scale features are aggregated through a top-down pathway with lateral projections:
\begin{equation}
\mathbf{M}_v = \mathrm{Flatten}\left(\mathrm{Conv}_{3\times3}(\mathrm{TD}(\{\phi_j(\mathcal{H}_j)\}_{j=1}^{4}))\right),
\end{equation}

where $\mathrm{TD}(\cdot)$ denotes recursive top-down upsampling with lateral summation, and $\phi_j$ denotes a $1\times1$ lateral projection layer. The resulting $\mathbf{M}_v \in \mathbb{R}^{B \times HW \times C_d}$ serves as the visual memory, which encodes both contextual visual information and direction-aware change cues, where $C_d$ denotes the decoder hidden dimension. Simultaneously, the refined textual embeddings from the two temporal images are concatenated and projected to form the semantic memory $\mathbf{M}_s \in \mathbb{R}^{B \times 2N \times C_d}$.

At decoding step $t$, let $h_t \in \mathbb{R}^{B \times 1 \times C_d}$ denote the hidden state generated from previously predicted words. The decoder independently queries the two memory banks to retrieve modality-specific context:
\begin{equation}
    C_v^t = \text{CrossAttn}(h_t, \mathbf{M}_v, \mathbf{M}_v),\,
    C_s^t = \text{CrossAttn}(h_t, \mathbf{M}_s, \mathbf{M}_s).
\end{equation}
Rather than simply adding the two contexts, we introduce a sample-wise visual-semantic consistency gate to adaptively modulate the semantic contribution. Specifically, the global visual and semantic summaries are first projected into a shared metric space, and their calibrated cosine similarity is used to estimate cross-modal consistency:

% We define this consistency as the cosine similarity between the global visual summary and the global semantic summary:
\begin{equation}
    \eta = \sigma \left( \alpha \cdot \frac{\langle W_v \bar{\mathbf{M}}_v, W_s \bar{\mathbf{M}}_s \rangle}{\|W_v \bar{\mathbf{M}}_v\| \cdot \|W_s \bar{\mathbf{M}}_s\|} + \beta \right),
\end{equation}
where $\bar{\mathbf{M}}_v$ and $\bar{\mathbf{M}}_s$ are global average-pooled visual and semantic memories, respectively. $W_v$ and $W_s$ are learnable projection matrices, while $\alpha$ and $\beta$ are learnable scaling and bias parameters. The gate value $\eta \in (0,1)$ controls the degree to which semantic context is incorporated into the decoding process. The final context is obtained as:

\begin{equation}
    C_{final}^t = C_v^t + \eta \cdot C_s^t.
\end{equation}

Finally, $C_{final}^t$ is fed into an FFN to predict the next-word distribution, and the whole framework is optimized using the standard token-level cross-entropy loss with ground-truth captions.

\section{Experiments and Analysis}\label{s4}
\label{sec:experiments}
\subsection{Datasets}
The LEVIR-CC dataset is a large-scale and widely adopted benchmark specifically constructed for RSICC, containing $10,077$ bi-temporal image pairs (256$\times$256 pixels, 0.5 m/pixel)~\cite{rsiccformer}. Collected from 20 regions across Texas, USA, these image pairs capture diverse urban development scenarios. Each sample is paired with five descriptive sentences, resulting in 50,385 change captions. Following the official splits, 6,815, 1,333, and 1,929 pairs are used for training, validation, and testing, respectively.

The WHU-CDC dataset provides an ultra-high-resolution perspective of urban dynamics~\cite{shi2024multitask}. It encompasses $7,434$ bi-temporal aerial image patches (256$\times$256 pixels) with a fine spatial resolution of 0.075 m/pixel, covering post-earthquake recovery in Christchurch, New Zealand. Each sample is annotated with five sentences describing the corresponding ground transitions, yielding a total of $37,170$ change captions. The dataset is partitioned into 5,947 training, 743 validation, and 744 test pairs.

\subsection{Implementation Details}
All experiments were implemented in PyTorch and trained on NVIDIA RTX 3090 GPUs. We optimized the network using the AdamW optimizer with a weight decay of 0.01. The initial learning rate was set to $1\times10^{-4}$ for newly initialized modules, while a 0.1 learning-rate multiplier was applied to the RemoteCLIP visual backbone. Training was conducted for 20K iterations with a batch size of 12. The learning rate was linearly warmed up for the first 500 iterations and then decayed to $1\times10^{-6}$ using a cosine annealing schedule. For semantic prior mining, we set $K=9$ and used a tag dropout rate of 30\% for all experiments, based on preliminary validation experiments.

\subsection{Evaluation Metrics}
To evaluate TrustCC, we employ four standard captioning metrics: BLEU-4 (B-4)~\cite{bleu}, METEOR (M.)~\cite{meteor}, ROUGE-L (R-L)~\cite{rouge}, and CIDEr-D (C.)~\cite{cider}. Additionally, following existing research~\cite{kcfi}, we report a unified metric to combine the above metrics:
\begin{equation}
    S_m^* = \frac{1}{4} \times (\text{BLEU-4} + \text{METEOR} + \text{ROUGE-L} + \text{CIDEr-D}).
\end{equation}

While the aforementioned metrics effectively measure linguistic fluency and semantic similarity, they fail to explicitly assess object-level hallucination~\cite{rohrbach2018object}. In RS applications, generating plausible but hallucinated captions severely undermines system trustworthiness.
To bridge this evaluation gap, we adapt the CHAIR (Caption Hallucination Assessment with Image Relevance) metric~\cite{rohrbach2018object} to the RSICC task. Specifically, for each image pair, we construct a reference object set by aggregating object mentions across all available ground-truth (GT) sentences. Under this protocol, a generated object mention is flagged as hallucinated if its canonical category is absent from this aggregated reference set. Based on this definition, we utilize two variants:

\begingroup
\footnotesize
\begin{align}
\text{CHAIR}_i &=
\frac{|\{\text{reference-based hallucinated object mentions}\}|}
{|\{\text{all generated object mentions}\}|},\\
\text{CHAIR}_s &=
\frac{|\{\text{sentences with reference-based object hallucinations}\}|}
{|\{\text{all generated sentences}\}|},
\end{align}
\endgroup
where $|\cdot|$ denotes the number of occurrences. $\text{CHAIR}_i$ (Instance-level) measures the proportion of hallucinated object mentions, while $\text{CHAIR}_s$ (Sentence-level) measures the proportion of generated sentences containing at least one such mention. These metrics provide a reference-based assessment of object hallucination, complementing conventional captioning metrics from an object-level perspective.

\begin{figure}[t!]
    \centering
    \captionsetup{
        justification=raggedright,   
        singlelinecheck=false,    
    }
    \includegraphics[width=1.0\columnwidth]{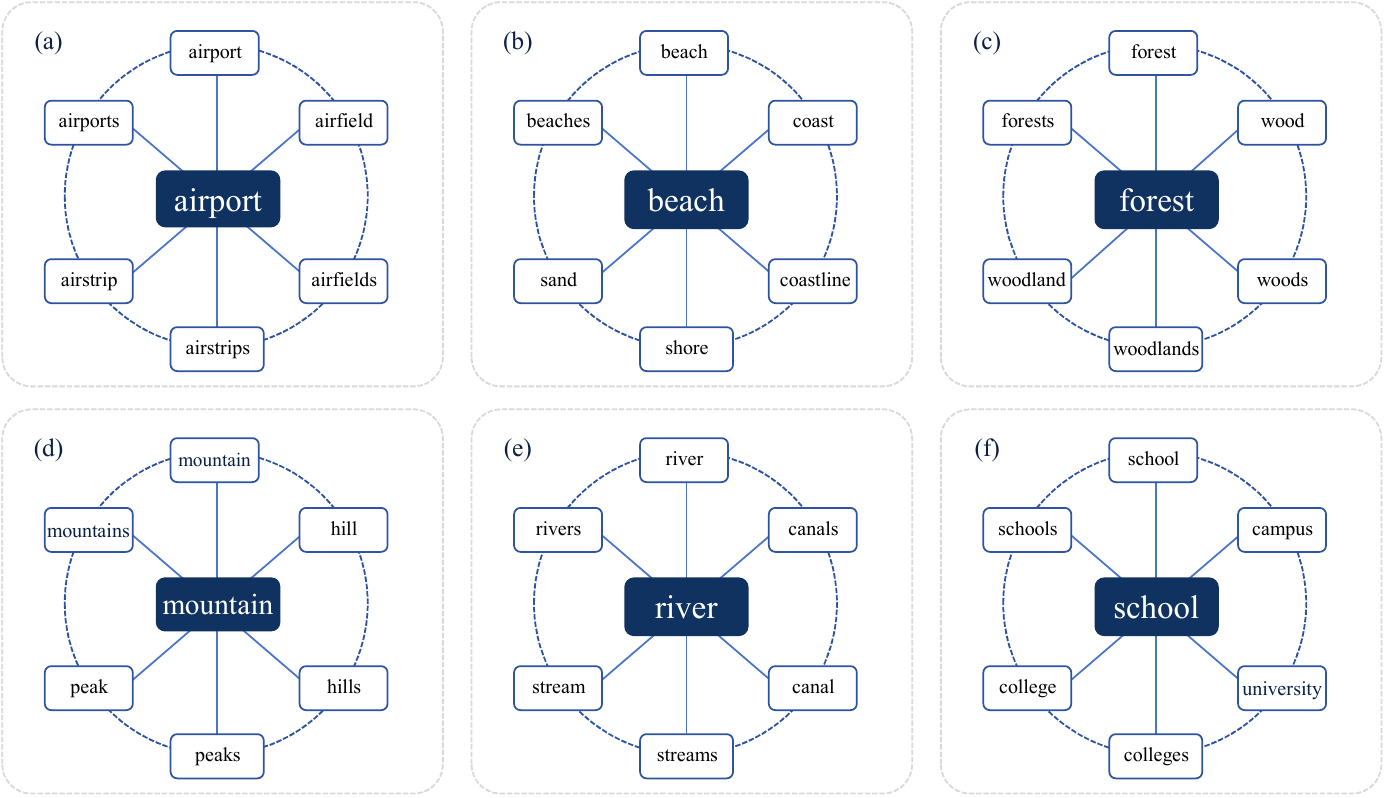}
    \caption{Examples from the CHAIR Synonym Dictionary, showing intra-class lexical variations and related expressions for each semantic concept.}
    \label{fig:synonym}
\end{figure}

To adapt CHAIR to the RS domain, we evaluate the parsed entities using a canonical RSICC object ontology with $M$ categories, which is kept consistent with the semantic category set $\mathcal{V}$ defined in Sec.~\ref{subsec:prior_mining}. Crucially, following standard evaluation procedures in grounded image captioning \cite{rohrbach2018object, lu2018neural}, we apply text normalization to prevent false penalties arising from lexical diversity (e.g., synonyms like ``forest'' vs. ``woods'') or grammatical inflections (e.g., ``river'' vs. ``rivers''). Object mentions from both generated and ground-truth captions are mapped to their corresponding canonical entities in $\mathcal{V}$ using a synonym dictionary. Fig.~\ref{fig:synonym} illustrates representative examples of the constructed synonym mapping, while the complete dictionary is available in the released codebase. To avoid test-set data leakage, this dictionary is constructed from canonical category names, common lexical variants, and training-set vocabulary statistics. This normalization enables a more robust approximation of object-level factual consistency rather than mere string-matching fidelity.

For fair comparison, CHAIR scores of all baseline methods are computed using the same evaluation protocol and synonym dictionary, as implemented in our released codebase.

\subsection{Comparisons With SOTAs}
\label{subsec:SOTAs}
To validate the effectiveness and robustness of TrustCC, we conduct comprehensive comparisons against representative SOTA RSICC methods, including MCCFormers-D~\cite{iccv21}, RSICCFormer~\cite{rsiccformer}, Prompt-CC~\cite{prompt-cc}, Chg2Cap~\cite{chg2cap}, SparseFocus~\cite{sun2024lightweight}, and KCFI~\cite{kcfi}. Notably, these selected benchmarks encompass a diverse set of modern architectural designs, ranging from specialized Transformers to foundational vision models and large language models (LLMs). Furthermore, they span a broad spectrum of learning paradigms, covering standard single-task generation, multi-task learning, prompt learning, and multimodal instruction tuning. 

\subsection{Experimental Results}
\subsubsection{Quantitative Evaluation} 
Tables~\ref{levircc} and \ref{whucdc} summarize the quantitative comparisons on the LEVIR-CC and WHU-CDC datasets. TrustCC attains the best $S_m^*$ score of 79.79 and 88.91, alongside the highest CIDEr-D scores of 139.24 and 159.85 among all competitors. More notably, TrustCC consistently suppresses hallucinations, reducing $\text{CHAIR}_i$ to 8.72\% and 10.87\%, and $\text{CHAIR}_s$ to 7.26\% and 3.76\%, compared with KCFI (10.31\%/12.63\% and 8.76\%/5.11\%, respectively), despite the latter's reliance on an auxiliary CD task for explicit spatial localization.

These improvements align with the proposed design: the RemoteCLIP priors ground the generation in a potential semantic space, while the asymmetric perception enriches fine-grained transition cues. Together, they improve both semantic expressiveness and factual reliability, leading to consistent gains in metrics such as CIDEr-D, whose TF-IDF weighting explicitly emphasizes rare, informative words rather than generic high-frequency phrases. In contrast, BLEU-4 shows only marginal changes, reflecting its sensitivity to local $n$-gram matching rather than semantic correctness. Notably, the lower CHAIR scores further indicate improved consistency between generated object mentions and reference captions. Overall, these results demonstrate that TrustCC achieves a favorable balance between semantic richness and factual reliability, improving both descriptive quality and visual grounding across diverse change scenarios.

\subsubsection{Decoupled Evaluation} 
A closer inspection of Tables~\ref{levircc} and \ref{whucdc} reveals two notable observations. First, the WHU-CDC dataset achieves higher overall CIDEr-D scores than LEVIR-CC, yet concurrently exhibits higher instance-level hallucination rates ($\text{CHAIR}_i$). Second, across both datasets, instance-level hallucination rates are consistently higher than sentence-level ones ($\text{CHAIR}_s$), which differs from the typical aggregation behavior between the two metrics.

To quantitatively analyze these patterns, we perform a decoupled evaluation in Table~\ref{decoupled_analysis}, stratifying the test sets into ``Changed'' and ``Unchanged'' subsets. The results indicate that the WHU-CDC test set contains a larger proportion of unchanged samples (508 unchanged vs. 236 changed). Since unchanged captions are highly templated, they yield near-perfect scores (e.g., 96.85\% BLEU-4), thereby skewing the overall CIDEr-D upwards. In contrast, hallucination metrics are more sensitive to changed samples, where object-level descriptions are more frequently required. When evaluated on the ``Changed'' subset alone, the metrics show more consistent behavior across both datasets, where sentence-level hallucination rates are higher than instance-level ones, aligning with expected tendencies under balanced evaluation settings.

\subsubsection{Qualitative Evaluation}
\begin{figure*}[!t]
\centering
\includegraphics[width=\textwidth,height=0.85\textheight,keepaspectratio]{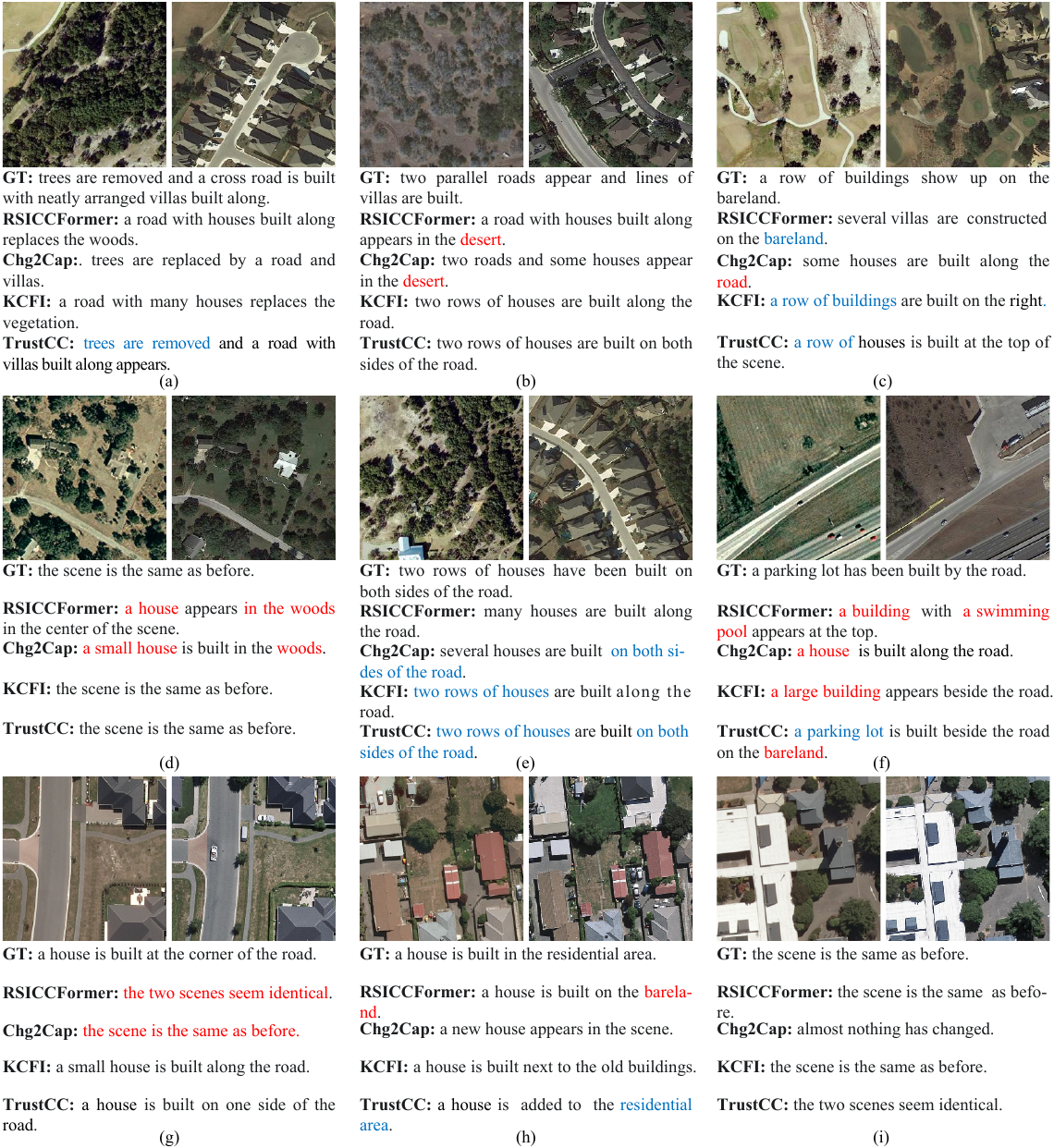}
\caption{Qualitative comparison of change captioning results generated by different methods on the LEVIR-CC (a–f) and WHU-CDC (g–i) datasets. Blue text highlights correct and more detailed descriptions, while red text indicates incorrect or hallucinated content.}
\label{cclevir30}
\end{figure*}

Fig.~\ref{cclevir30} visualizes representative change captioning results generated by different competitors, with the examples sampled from the LEVIR-CC (a-f) and WHU-CDC (g-i) datasets. Blue text highlights more accurate and detailed phrases, while red text denotes incorrect ones.

As illustrated in scenario (a), the transition involves both the disappearance of vegetation and the emergence of complex road structures. While some baseline algorithms offer less complete or less direction-specific descriptions, TrustCC captures the transition from vegetation removal to road construction. This explicit disentanglement of additive and subtractive dynamics enables the framework to perceive the intrinsic directionality of changes, yielding more compositional and semantically rich descriptions. Furthermore, example (f) presents a particularly challenging case where a flat parking lot is easily confused with buildings. Most competitors remain prone to visual hallucinations, fabricating non-existent entities such as a ``swimming pool'' or ``large building''. In contrast, TrustCC correctly identifies the ``parking lot''; although it generates a minor spatial-contextual inaccuracy (``on the bareland''), its success in grasping the precise entity category underscores the effectiveness of semantic priors. This suggests that the VLM-derived semantic priors may help constrain the decoder's output space, reducing severe object hallucinations. In example (h), some baselines fail to anchor the change within the residential scene, TrustCC exhibits competitive scene-level understanding by correctly identifying the ``residential area'', suggesting our cross-modal alignment in anchoring descriptions at the appropriate level of abstraction.

Collectively, these qualitative observations substantiate the quantitative superiority reported in Tables~\ref{levircc} and \ref{whucdc}, confirming TrustCC's ability to generate both detailed and factually reliable descriptions.

\begin{table*}[t]
\centering
\caption{Quantitative comparison of TrustCC on the LEVIR-CC dataset. $\downarrow$ indicates lower is better.}
\label{levircc}
\renewcommand{\arraystretch}{1.23} % 稍微增加行高，让排版更舒展
\setlength{\tabcolsep}{1.2mm} 
% 【核心魔法：压缩列间距】
% 默认值通常是 6pt (约2.1mm)。我们把它调小到 1.5mm (或更小如 3pt)。
% 内部空白变少了，\resizebox 为了撑满 0.92\textwidth，就会加大缩放比例，导致字体变大！
\resizebox{0.9\textwidth}{!}{
% 【魔法所在】：
% 最前面的 @{\hspace{4mm}} 让左侧横线多伸出 4mm
% 最后面的 @{\hspace{4mm}} 让右侧横线多伸出 4mm
\begin{tabular}{@{\hspace{2.5mm}}l | c | c c c c c | c c@{\hspace{1mm}}}
\toprule
\multirow{2}{*}{\textbf{Method}} & \multirow{2}{*}{\textbf{Ref.}} & \multicolumn{7}{c}{\textbf{Metrics}} \\
\cmidrule{3-9} % 画一根从第3列到第9列的短横线，完美复刻你的截图效果
 & & BLEU-4 & METEOR & ROUGE$_L$ & CIDEr-D & $S_m^*$ & CHAIR$_i \downarrow$ & CHAIR$_s \downarrow$ \\
\midrule
MCCFormers-D~\cite{iccv21}  & ICCV21 & 62.96 & 38.54 & 71.85 & 131.22 & 76.14 & 15.44 & 12.65 \\
RSICCFormer~\cite{rsiccformer}  & TGRS22 & 63.70 &38.89& 73.22 & 132.04& 76.96 & 14.63 & 10.73 \\
Prompt-CC~\cite{prompt-cc}       & TGRS23 & 63.47 & 39.43& 73.76 & 136.51 & 78.29 & 14.02 & 10.26 \\
Chg2Cap~\cite{chg2cap}          & TIP23 & \textbf{64.43} & 40.12 & 75.10 & 136.67 & 79.08 &  12.51& 9.59 \\

SparseFocus~\cite{sun2024lightweight}                  & JSTARS24& 62.74 & 39.87 & 74.72 & 137.21 & 78.63 & 13.49 &9.80  \\
% DiffusionRSCC~\cite{diffusionrscc}& TGRS25& 0.0000 & 0.0000 & 0.0000 & 0.0000 & 0.0000 & 0.0000 & 0.0000 \\
KCFI~\cite{kcfi}                & TIP25& 64.31 & 39.56 & \textbf{75.51} & 138.10 & 79.37&  10.31 &8.76 \\
% RSCaMa~\cite{chg2cap}           & TGRS24 & 0.0000 & 0.0000 & 0.0000 & 0.0000 & 0.0000 & 0.0000 & 0.0000 \\
\midrule
\textbf{TrustCC}                 & \textbf{Ours} & 63.66 & \textbf{40.83} & 75.44 & \textbf{139.24} & \textbf{79.79} & \textbf{8.72} & \textbf{7.26} \\
\bottomrule
\end{tabular}
}
\end{table*}

\begin{table*}[t]
\centering
\caption{Quantitative comparison of TrustCC on the WHU-CDC dataset. $\downarrow$ indicates lower is better.}
\label{whucdc}
\renewcommand{\arraystretch}{1.23} % 稍微增加行高，让排版更舒展
\setlength{\tabcolsep}{1.2mm} 
% 【核心魔法：压缩列间距】
% 默认值通常是 6pt (约2.1mm)。我们把它调小到 1.5mm (或更小如 3pt)。
% 内部空白变少了，\resizebox 为了撑满 0.92\textwidth，就会加大缩放比例，导致字体变大！
\resizebox{0.9\textwidth}{!}{
% 【魔法所在】：
% 最前面的 @{\hspace{4mm}} 让左侧横线多伸出 4mm
% 最后面的 @{\hspace{4mm}} 让右侧横线多伸出 4mm
\begin{tabular}{@{\hspace{2.5mm}}l | c | c c c c c | c c@{\hspace{1mm}}}
\toprule
\multirow{2}{*}{\textbf{Method}} & \multirow{2}{*}{\textbf{Ref.}} & \multicolumn{7}{c}{\textbf{Metrics}} \\
\cmidrule{3-9} % 画一根从第3列到第9列的短横线，完美复刻你的截图效果
 & & BLEU-4 & METEOR & ROUGE$_L$ & CIDEr-D & $S_m^*$ & CHAIR$_i \downarrow$ & CHAIR$_s \downarrow$ \\
\midrule
MCCFormers-D~\cite{iccv21}   & ICCV21 & 61.83 & 41.55 & 77.10 & 146.34 & 81.70 & 25.71 & 11.29\\
RSICCFormer~\cite{rsiccformer}   & TGRS22 &62.50  & 42.47 &78.43  & 148.71&83.03 & 25.48 & 10.62 \\
Prompt-CC~\cite{prompt-cc}       & TGRS23 & 66.32 & 43.10 & 79.52 & 151.69 & 85.16 & 21.25 & 9.41 \\
% Semantic-CC~\cite{semantic-cc}   & Venue23& 0.0000 & 0.0000 & 0.0000 & 0.0000 & 0.0000 & 0.0000 & 0.0000 \\
Chg2Cap~\cite{chg2cap}            & TIP23  & 66.18 & 45.31 & 81.39 & 154.77 & 86.91& 15.60 & 7.26\\

SparseFocus~\cite{sun2024lightweight}                  & JSTARS24& 65.35 & 44.16 & 80.94 & 153.05 & 85.88 & 18.34 & 8.47 \\
% DiffusionRSCC~\cite{diffusionrscc}& TGRS25& 0.0000 & 0.0000 & 0.0000 & 0.0000 & 0.0000 & 0.0000 & 0.0000 \\
KCFI~\cite{kcfi}                 & TIP25 & \textbf{67.51} & 45.08 &81.26 & 157.11 & 87.74 & 12.63& 5.11\\
% RSCaMa~\cite{chg2cap}           & TGRS24 & 0.0000 & 0.0000 & 0.0000 & 0.0000 & 0.0000 & 0.0000 & 0.0000 \\
\midrule
\textbf{TrustCC}                 & \textbf{Ours} & 67.03 & \textbf{46.34} & \textbf{82.41} & \textbf{159.85} & \textbf{88.91} & \textbf{10.87} & \textbf{3.76} \\
\bottomrule
\end{tabular}
}
\end{table*}

\begin{table*}[ht]
\centering
\caption{Decoupled performance evaluation of TrustCC on the test sets.\\ $\downarrow$ indicates lower is better.}
\label{decoupled_analysis}

\begin{tabular}{l|c|ccccc|cc}
\toprule
\textbf{Dataset} & \textbf{Subset} & \textbf{Samples} & \textbf{B-4} & \textbf{M.} & \textbf{R-L} & \textbf{C.} & \textbf{CHAIR$_i \downarrow$} & \textbf{CHAIR$_s \downarrow$} \\
\midrule

\multirow{3}{*}{LEVIR-CC} 
& Changed & 964  & 38.49 & 28.00 & 53.14 & 68.76 & 6.65 & 11.62 \\
& Unchanged & 965 & 96.52 & 74.49 & 97.72 & -- & 100.00 & 2.90 \\
\cmidrule{2-9}
& All Samples & 1929 & 63.66 & 40.83 & 75.44 & 139.24 & 8.72 & 7.26 \\
\midrule

\multirow{3}{*}{WHU-CDC}
& Changed & 236 & 32.41 & 23.99 & 47.56 & 63.03 & 7.17 & 8.05 \\
& Unchanged & 508 & 96.85 & 75.76 & 98.60 & -- & 100.00 & 1.77 \\
\cmidrule{2-9}
& All Samples & 744 & 67.03 & 46.34 & 82.41 & 159.85 & 10.87 & 3.76 \\
\bottomrule
\end{tabular}
\end{table*}

\begin{figure*}[t]
    \centering
    \includegraphics[width=\textwidth]{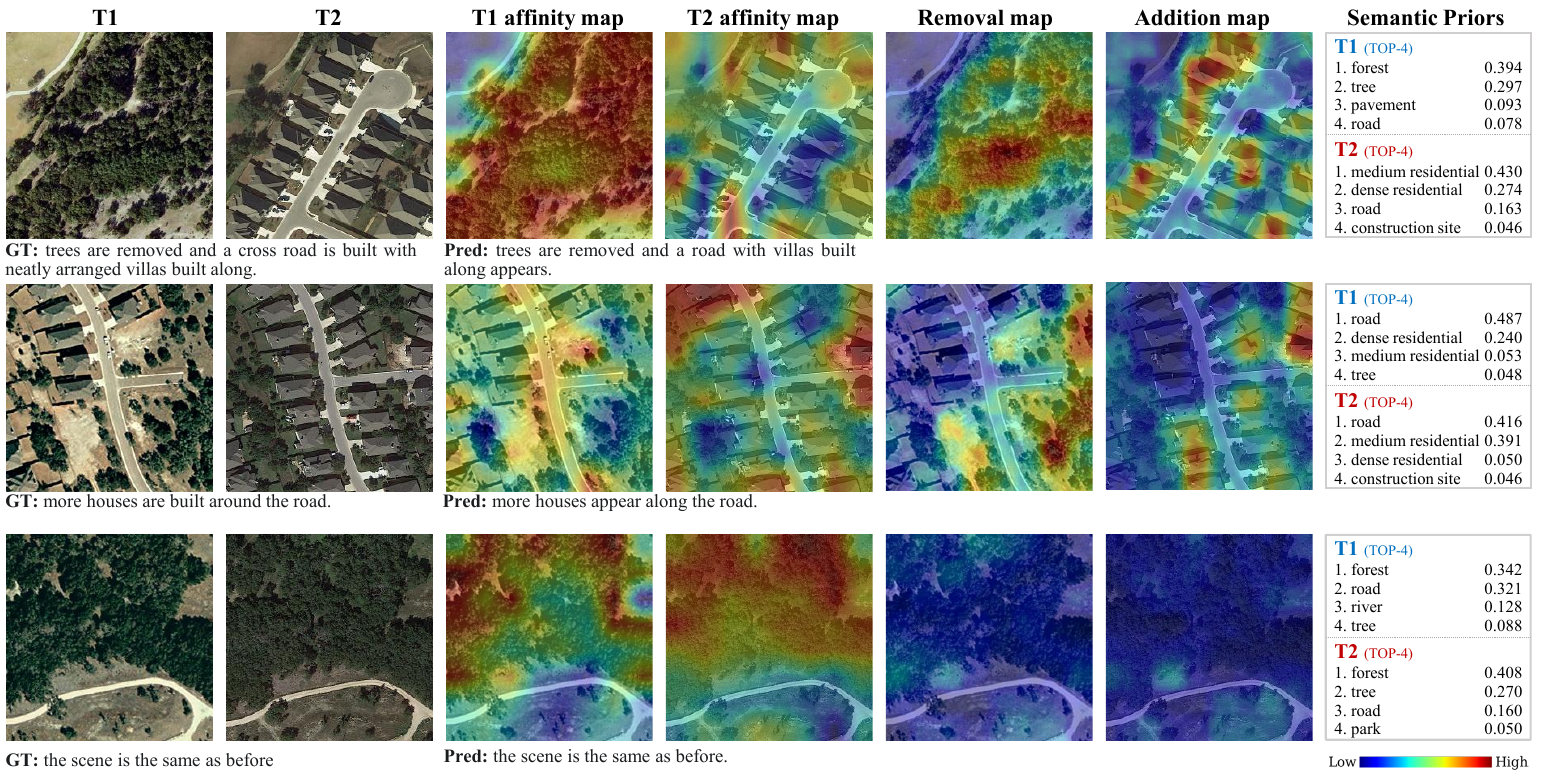}
    \caption{Visualization of semantic prior grounding and direction-aware change perception in TrustCC. The figure illustrates bi-temporal images (T1 and T2), semantic affinity maps, directional change maps (removal and addition), and top-4 semantic priors. }
    \label{fig:vis}
\end{figure*}

\subsection{Ablation Experiment and Analysis}
Table~\ref{tab:ablation_study} reports the results of our ablation study. The baseline uses the same visual backbone and Transformer decoder as TrustCC, but removes all proposed modules, including ZSPG, SACP, and DVFD, and adopts a conventional absolute-difference operator to model bi-temporal feature changes. Since SACP and DVFD are designed to leverage the semantic priors introduced by ZSPG, we perform an incremental ablation to evaluate their contributions under progressively enriched representations. We report BLEU-4 for linguistic quality, CIDEr-D for reference-based semantic alignment, and $\text{CHAIR}_i$ ($C_i$) for caption trustworthiness, while other metrics exhibit consistent trends.

\subsubsection{Effectiveness of ZSPG} 
Integrating scene-level semantic priors via ZSPG serves as the foundation for anchoring abstract visual changes to domain-specific concepts. The impact of this semantic anchoring is evident in Table~\ref{tab:ablation_study}, where the baseline augmented with ZSPG exhibits consistent improvements across both datasets. Specifically, CIDEr-D increases from 130.38 to 133.85 on LEVIR-CC and from 149.87 to 154.34 on WHU-CDC. Beyond metric gains, the decline in $\text{CHAIR}_i$ from 16.21\% to 13.73\% and from 21.13\% to 16.49\% underscores the role of RemoteCLIP knowledge in bridging the gap between raw pixels and semantic descriptors. These gains support our intuition that a zero-shot ``semantic scaffold'' can constrain the model's search space, thereby mitigating the risk of hallucinating entities that are visually ambiguous yet contextually improbable.

To interpret the effect of ZSPG, Fig.~\ref{fig:vis} visualizes the mined top-4 semantic priors and their corresponding affinity maps. The top-ranked priors generally align with the scene semantics of each timestamp, such as forest/tree-related priors for vegetation-dominated regions and residential/road-related priors for urbanized areas. Meanwhile, the affinity maps indicate that these semantic priors can be spatially grounded in the visual feature space, with high-response regions broadly corresponding to semantically relevant objects. Notably, in the unchanged case, the priors of the two timestamps remain largely consistent, which further suggests that ZSPG captures scene-level semantic correspondence rather than arbitrarily introducing change-related concepts. These observations provide intuitive evidence that ZSPG supplies meaningful visual-semantic priors for subsequent change perception and caption generation.

\subsubsection{Effectiveness of SACP} 
While ZSPG provides scene-level semantic priors, the perception of directional transitions is further sharpened by the SACP module. By explicitly disentangling bi-temporal features into asymmetric ``addition'' and ``removal'' streams, SACP alleviates the directionality ambiguity inherent in traditional symmetric operators. As detailed in Table~\ref{tab:ablation_study}, adding SACP on top of the ZSPG-prior leads to a clear CIDEr-D improvement, reaching 137.51 on LEVIR-CC and 158.02 on WHU-CDC. This suggests that direction-aware change modeling helps the network better capture transition-specific cues. Furthermore, the concurrent reduction of $\text{CHAIR}_i$ to 11.17\% and 13.32\% indicates that explicit modeling of ``what appears'' versus ``what vanishes'' provides the decoder with more reliable visual evidence.

Fig.~\ref{fig:vis} further provides a straightforward illustration of how SACP contributes to change perception. Guided by the semantic priors, the removal map tends to highlight regions associated with disappeared or weakened contents in $T_1$, while the addition map focuses more on newly emerged structures in $T_2$, such as roads and residential buildings. In the first two changed examples, this directional decomposition is consistent with both the ground-truth captions and the generated predictions, where removed trees and newly built houses or roads are correctly described. In the unchanged case, although the semantic priors and affinity maps still exhibit scene-level responses, the removal and addition maps remain relatively weak and scattered, and the model correctly predicts that the scene remains unchanged. This indicates that SACP provides interpretable directional cues rather than indiscriminately amplifying all visual differences.

\subsubsection{Analysis of Change Perception Strategies}
To further examine the internal mechanism of SACP, we compare it with several representative change perception strategies in Table~\ref{tab:SACP_ablation}. Among conventional symmetric operators, the absolute difference $|F_2-F_1|$ performs better than direct concatenation and cosine distance, indicating that explicitly capturing feature discrepancies is more effective than implicit feature fusion or similarity-based measurement. Nevertheless, these symmetric operators still lack the ability to distinguish directional changes. By introducing asymmetric addition/removal streams, even the variant without semantic guidance improves CIDEr-D from 136.72 to 137.41 on LEVIR-CC and from 156.77 to 157.71 on WHU-CDC, demonstrating the benefit of directional change decomposition. With semantic guidance and adaptive decoupling, the full SACP achieves the best CIDEr-D and $\text{CHAIR}_i$, reaching 139.24 and 159.85 CIDEr-D while reducing $\text{CHAIR}_i$ to 8.72\% and 10.87\%, respectively. These results suggest that SACP effectively enhances change-aware semantic representation while improving the factual reliability of generated captions.

\subsubsection{Effectiveness of DVFD} 
Following the first two stages, DVFD is introduced as the final fusion component of our framework, which integrates visual representations and semantic priors for caption generation. As shown in Table~\ref{tab:ablation_study}, DVFD improves hallucination-related metrics while yielding moderate changes in reference-based scores, with CIDEr-D of 136.72 and 156.77 on LEVIR-CC and WHU-CDC, respectively. Moreover, it consistently reduces $\text{CHAIR}_i$ to 10.39\% and 12.60\%, and achieves the best hallucination suppression when combined with SACP (8.72\% and 10.87\%).
These results suggest that DVFD contributes to improved factual reliability while maintaining competitive reference-based performance in generated descriptions. In particular, it provides a more stable and effective integration of visual and semantic signals during decoding, which may help mitigate the impact of uncertainty  from earlier representations.

\begin{table}[!t]
\centering
\caption{Ablation study of different modules. \\ $\downarrow$ indicates lower is better.}
\label{tab:ablation_study}
\renewcommand{\arraystretch}{1.2} 
\setlength{\tabcolsep}{4pt} % 稍微收缩列间距以适应9列数据

\begin{tabular}{ccc ccc ccc} 
\toprule
\multirow{2}{*}{ZSPG} & \multirow{2}{*}{SACP} & \multirow{2}{*}{DVFD} & \multicolumn{3}{c}{LEVIR-CC} & \multicolumn{3}{c}{WHU-CDC} \\
\cmidrule(lr){4-6} \cmidrule(lr){7-9} 
& & & B-4 & C. & $C_i \downarrow$ & B-4 & C. & $C_i \downarrow$ \\
\midrule
% \multicolumn{3}{c}{Baseline}  \\
% \midrule 
$\times$     & $\times$     & $\times$     & 62.04 & 130.38 & 16.21 & 62.61 & 149.87 & 21.13\\ 
$\checkmark$ & $\times$     & $\times$     & 62.57 & 133.85 & 13.73 & 63.77 & 154.34 & 16.49 \\

$\checkmark$ & $\checkmark$ & $\times$     & 63.80 & 137.51 & 11.17 & 66.34 & 158.02 & 13.32 \\
$\checkmark$ & $\times$     & $\checkmark$ & \textbf{64.12} & 136.72 & 10.39  & 65.52 & 156.77 & 12.60 \\
% \midrule
$\checkmark$ & $\checkmark$ & $\checkmark$ & 63.66 & \textbf{139.24} & \textbf{8.72} & \textbf{67.03} & \textbf{159.85} & \textbf{10.87} \\
\bottomrule
\end{tabular}
\end{table}

\begin{table}[t]
\centering
\caption{Performance comparison of different change perception operators.}
\label{tab:SACP_ablation}
\renewcommand{\arraystretch}{1.2} % 稍微增加行高，让打钩打叉更好看
\setlength{\tabcolsep}{3pt} % 稍微缩小列间距以适应增加的列
\begin{tabular}{l c ccc ccc} 
\toprule
\multirow{2}{*}{Strategy} & \multirow{2}{*}{Guidance} & \multicolumn{3}{c}{LEVIR-CC} & \multicolumn{3}{c}{WHU-CDC} \\
\cmidrule(lr){3-5} \cmidrule(lr){6-8} 
& & B-4 & C & $C_i \downarrow$ & B-4 & C & $C_i \downarrow$ \\
\midrule
$|F_2 - F_1|$              & $\times$     & \textbf{64.12} & 136.72 & 10.39 & 65.52 & 156.77 & 12.60 \\
$[F_1, F_2]$               & $\times$     & 62.88 & 136.11 & 10.71 & 65.28 & 156.03 & 13.27 \\
$1 - \text{cos}(F_1, F_2)$ & $\times$     & 62.97 & 135.57 & 11.18 & 65.07 & 155.49 & 12.92 \\
Asym (w/o G)               & $\times$     & 63.25 & 137.41 & 10.02  & 65.93 & 157.71 & 12.14 \\
Asym ($\lambda = 0$)       & $\checkmark$ & 63.51 & 138.29 & 9.61  & \textbf{67.19} & 158.82 & 11.33 \\
Asym ($\lambda = 1$)       & $\checkmark$ & 63.38 & 137.74 & 9.13  & 66.21 & 158.06 & 11.86 \\
\textbf{SACP} & $\checkmark$ & 63.66 & \textbf{139.24} & \textbf{8.72} & 67.03 & \textbf{159.85} & \textbf{10.87} \\
\bottomrule
\end{tabular}
\end{table}

\subsection{Discussion}
Synthesizing the quantitative results in Tables~\ref{levircc} and \ref{whucdc} with the qualitative evidence in Fig.~\ref{cclevir30}, TrustCC exhibits a favorable balance between descriptive richness and factual reliability. Among the compared methods, TrustCC achieves the best $S_{m}^{*}$ scores of 79.79 and 88.91 on LEVIR-CC and WHU-CDC, respectively, while consistently maintaining the lowest $\text{CHAIR}_i$ and $\text{CHAIR}_s$ scores. This dual improvement is important because conventional captioning metrics alone often fail to capture factual inaccuracies. As demonstrated by the decoupled analysis of WHU-CDC in Table~\ref{decoupled_analysis}, a high overall CIDEr-D score can be partly driven by correctly predicting templated ``no change'' captions for unchanged pairs, thereby masking hallucinations that occur in more complex changed scenarios. Therefore, integrating CHAIR evaluation, especially when stratified across different change types, provides a complementary perspective on the consistency between generated object mentions and reference descriptions. However, a remaining limitation of TrustCC is its relatively conservative language style, which prioritizes factual grounding over abstract human-like summarization and may partly account for its lower BLEU-4 scores.

Another limitation concerns the evaluation of object hallucination. Since GT sentences in RSICC primarily describe salient changes rather than exhaustively enumerate all visible objects, visually present objects omitted from the reference descriptions may be incorrectly flagged as hallucinated. To mitigate incomplete object coverage, the original CHAIR metric~\cite{rohrbach2018object} combines object segmentation annotations with human-written reference captions. However, existing RSICC benchmarks lack comprehensive object-level annotations of bi-temporal scenes, and acquiring such annotations for large-scale RS datasets would incur substantial annotation costs. Given these considerations, our adapted CHAIR aggregates object mentions across all available GT sentences to broaden reference coverage, enabling practical and reproducible object hallucination assessment without requiring additional annotations. Consequently, the reported CHAIR scores should be interpreted within the scope of reference-based evaluation. Incorporating more comprehensive object-level annotations to further improve hallucination assessment in RSICC remains an important direction for future research.

Table~\ref{tab:arch_efficiency} compares the architectural complexity and efficiency of different methods. The reported parameters denote trainable parameters and exclude frozen LLM decoders for LLM-based methods, while FLOPs include the visual backbone and are measured or reported under an input size of $256\times256$. Compared with Prompt-CC, which also adopts a CLIP-based visual backbone, TrustCC uses slightly fewer parameters (190.1M vs. 196.3M) but higher FLOPs (42.0G vs. 19.9G), mainly due to the additional visual-semantic interaction and addition/removal change decomposition. Nevertheless, TrustCC is substantially more efficient than KCFI, reducing parameters from 305.7M to 190.1M and FLOPs from 429.0G to 42.0G. Considering the gains in captioning accuracy and hallucination suppression, the overall computational cost remains acceptable.

\begin{table}[!t]
\centering
\caption{\mbox{Comparisons of model architecture and efficiency.}}
\label{tab:arch_efficiency}
\renewcommand{\arraystretch}{1.18}
\setlength{\tabcolsep}{3.2pt}
\begin{tabular}{c c c c c} 
\toprule
Method & Backbone & \makecell{Foundation\\Model} & Params(M) & FLOPs(G) \\ 
\midrule
MCCFormers-D & \makecell{ResNet101} & -- & 135.0 & 25.1 \\
RSICCFormer  & \makecell{ResNet101} & -- & 145.3 & 27.1 \\
Prompt-CC    & \makecell{CLIP\\ViT-B/32} & VLM+LLM& 196.3 & 19.9 \\
Chg2Cap      & \makecell{ResNet101} & -- & 286.5 & 232.1 \\
SparseFocus          & \makecell{ResNet101} & -- & 117.5 & 21.5 \\
KCFI         & \makecell{CLIP\\ViT-L/14} & VLM+LLM & 305.7 & 429.0 \\
\midrule
Ours         & \makecell{RemoteCLIP\\ViT-B/32} & VLM & 190.1 & 42.0 \\ 
\bottomrule
\end{tabular}
\end{table}

\section{Conclusion}\label{s5}
In this article, we have proposed TrustCC to address two critical concerns in RS image change captioning: the semantic ambiguity that leads to object hallucination and the insufficient directionality of conventional change representations. For the former, TrustCC introduces a zero-shot semantic prior grounding strategy, which mines scene-level semantic priors from bi-temporal images using RemoteCLIP and grounds them into visual features through cross-modal interaction. This design provides explicit semantic cues without requiring dense semantic annotations, thereby reducing the risk of generating visually unsupported entities. For the latter, TrustCC develops a semantic-guided asymmetric change perception module to decompose bi-temporal differences into addition and removal streams, offering more explicit evidence for describing newly appeared and disappeared objects. Finally, a dynamic visual-semantic fusion decoder further regulates semantic priors during decoding based on cross-modal consistency.

Beyond model design, we adapt the CHAIR metric to the RSICC task by constructing a remote-sensing-oriented object ontology and synonym mapping protocol, enabling reference-based assessment of object hallucination to complement conventional captioning metrics. Extensive experiments on LEVIR-CC and WHU-CDC demonstrate that TrustCC achieves competitive captioning performance and generally lower object hallucination rates under the adapted CHAIR evaluation protocol.

For future research, we will further explore lightweight architectures and more fine-grained semantic grounding strategies. In addition, incorporating richer multimodal priors or structured knowledge constraints may further improve the factual reliability and interpretability of change captions in complex RS scenarios.

\bibliographystyle{IEEEtran}
\bibliography{references}

\end{document}